\documentclass[sigconf]{acmart}
\renewcommand\footnotetextcopyrightpermission[1]{}
\setcopyright{none}
\acmConference[LASS '26]{The 2nd Workshop on LLM Agents for Social Simulation}{November 8, 2026}{Rome, Italy}
\acmBooktitle{The 2nd Workshop on LLM Agents for Social Simulation (LASS '26), co-located with CIKM 2026 (Under Review)}
\acmDOI{}
\acmISBN{}
\acmYear{2026}

\usepackage{booktabs}
\usepackage{multirow}
\usepackage{graphicx}
\usepackage{xcolor}
\usepackage{amsmath}
\usepackage{microtype}
\usepackage{enumitem}
\usepackage{siunitx}
\usepackage{tikz}
\usetikzlibrary{positioning,arrows.meta,shapes.geometric}

\newcommand{\CMIMAE}{1.450}
\newcommand{\PlaceboMAE}{1.145}
\newcommand{\SyntheticMAE}{1.135}
\newcommand{\OracleMAE}{0.940}
\newcommand{\PrimaryDelta}{0.315}
\newcommand{\PrimaryCILow}{0.170}
\newcommand{\PrimaryCIHigh}{0.462}
\newcommand{\PlaceboDelta}{0.010}
\newcommand{\PlaceboCILow}{-0.100}
\newcommand{\PlaceboCIHigh}{0.113}
\newcommand{\OracleDelta}{0.510}
\newcommand{\OracleCILow}{0.348}
\newcommand{\OracleCIHigh}{0.677}
\newcommand{\SyntheticOracleDelta}{0.195}
\newcommand{\SyntheticOracleCILow}{0.087}
\newcommand{\SyntheticOracleCIHigh}{0.307}

\title[Predictive Value of Explicit Interaction in LLM-Agent Social Simulation]{Explicit Interaction Does Not Automatically \\ Provide Predictive Value in LLM-Agent Social Simulation}

\author{Wanying He}
\affiliation{\institution{School of Artificial Intelligence, Wuhan University}\city{Wuhan}\country{China}}
\email{wanying.he@whu.edu.cn}

\author{Zhentao Li}
\affiliation{\institution{School of Artificial Intelligence, Wuhan University}\city{Wuhan}\country{China}}
\additionalaffiliation{\institution{Cognitive Language and Information Lab, Wuhan University}\city{Wuhan}\country{China}}
\email{zhentao.li@whu.edu.cn}

\author{Chenying Lin}
\affiliation{\institution{School of Artificial Intelligence, Wuhan University}\city{Wuhan}\country{China}}
\additionalaffiliation{\institution{Cognitive Language and Information Lab, Wuhan University}\city{Wuhan}\country{China}}
\email{birdy_lin@whu.edu.cn}

\author{Shengxin Xiao}
\affiliation{\institution{School of Artificial Intelligence, Wuhan University}\city{Wuhan}\country{China}}
\additionalaffiliation{\institution{Cognitive Language and Information Lab, Wuhan University}\city{Wuhan}\country{China}}
\email{shengxin.xiao@whu.edu.cn}

\author{Min Peng}
\authornote{Corresponding author.}
\affiliation{\institution{School of Artificial Intelligence, Wuhan University}\city{Wuhan}\country{China}}
\email{pengm@whu.edu.cn}

\begin{document}
\begin{abstract}
LLM-agent social simulations often reenact interaction because the underlying human process is social. Yet reproducing a social process is not the same as demonstrating that the interaction itself is predictively necessary: explicit rollout may add useful signal, merely consume more computation, or induce unnecessary changes in prediction. We study these possibilities using DEBATE, a benchmark in which four people report their private opinions, discuss a topic over three rounds, and then report their opinions again. We compare six prediction conditions organized around three questions. \textbf{First, how much can be predicted without interaction?} Initial Persistence and One-shot Independent provide low-compute references from the observed initial state. \textbf{Second, does explicit rollout add value beyond additional iterative computation or socially structured exposure?} Compute-matched Independent (CMI), Placebo Interaction, and Synthetic Interaction share the same model-compute schedule while respectively using private reflection, non-contingent same-topic interaction playback, and reciprocal interaction among the focal agents. \textbf{Third, does observed human interaction contain predictive signal that synthetic rollout fails to recover?} Human Trace conditions the same endpoint predictor on the focal participant's actual discussion history. Our target is predictive validity: how accurately each condition predicts the participant's true final private opinion, measured primarily by mean absolute error (MAE).

Synthetic improves MAE over CMI but shows no detectable advantage over Placebo, while Human Trace outperforms Synthetic. To understand this pattern, we examine whether interaction helps the predictor update only when a participant's opinion actually changes. Exploratory diagnostics show that observed human interaction helps identify genuine changes, including their direction, but is also associated with substantially more unnecessary updates for participants whose opinions remain stable; Human Trace shows no detectable aggregate MAE improvement over One-shot. \textbf{This points to update selection as the key challenge: interaction is predictively useful only when the model can distinguish evidence that warrants revision from evidence that should leave its prediction unchanged.}
\end{abstract}
\maketitle

\begin{figure*}[t]
\centering
\includegraphics[draft=false,width=\textwidth]{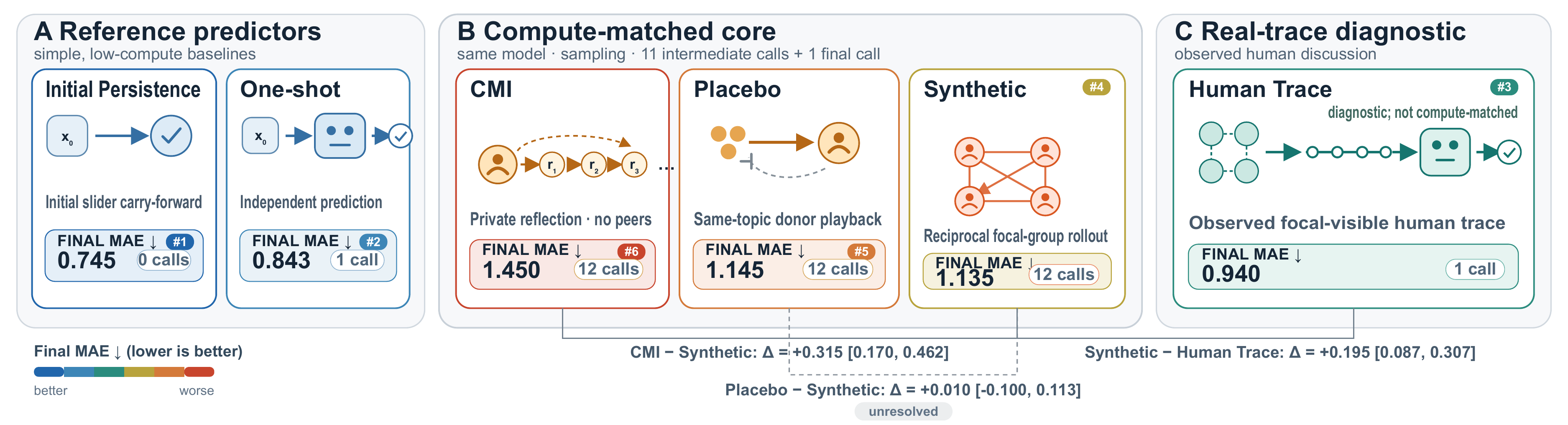}
\caption{Six prediction conditions and headline Final-MAE results. CMI, Placebo, and Synthetic form the compute-matched core; Human Trace is a separate non-compute-matched diagnostic. The primary CMI--Synthetic comparison favors Synthetic. Placebo--Synthetic jointly changes focal-group specificity and reciprocal contingency; its unresolved contrast does not establish equivalence.}
\Description{The supplied architecture-and-results diagram groups two reference predictors, three compute-matched conditions, and a separate Human Trace diagnostic. It shows all six Final MAEs, the primary CMI minus Synthetic contrast, the unresolved Placebo minus Synthetic contrast, and the diagnostic Synthetic minus Human Trace contrast.}
\label{fig:decomposition}
\end{figure*}

\section{Introduction}
Explicit interaction is a common design choice in social simulation with large language model (LLM) agents: generated actions enter other agents\textquotesingle{} contexts and shape subsequent behavior \cite{park2022social,park2023generative,yang2024oasis,piao2025agentsociety}. Evaluating this choice requires distinguishing \emph{process fidelity}, the resemblance between simulated and human behavior, from \emph{predictive validity}, the accuracy of predicted human outcomes. A human process can involve genuine social interaction while its eventual outcome remains predictable from the initial state. For endpoint prediction, the methodological question is whether reenacting that interaction adds predictive information beyond strong independent inference.

DEBATE \cite{chuang2026debate} provides a human-grounded test: four people privately report their opinions, discuss a topic over three rounds, and then privately report their opinions again. The paired initial states, discussion traces, and final reports let us compare prediction strategies against the same observed outcome. Our practical objective is to predict each participant\textquotesingle{}s true final private opinion as accurately as possible, measured primarily by mean absolute error (MAE). We ask: \emph{does explicitly generating reciprocal multi-agent interaction improve predictive validity over strong non-interactive alternatives?}

Our six-condition design addresses three questions (Figure~\ref{fig:decomposition}). To establish how much is predictable without interaction, Initial Persistence carries the initial opinion forward and One-shot Independent predicts directly from the focal initial state. To test rollout beyond iterative computation or socially structured exposure, Compute-matched Independent (CMI), Placebo Interaction, and Synthetic Interaction use a matched logical compute schedule for private reflection, non-contingent same-topic playback, and reciprocal focal-group rollout, respectively. To assess human information beyond generated interaction, Human Trace supplies the observed pre-final discussion to the same predictor as a non-compute-matched diagnostic. Synthetic improves over CMI but shows no detectable Final-MAE advantage over Placebo; Human Trace outperforms Synthetic. Exploratory diagnostics suggest that the real trace provides useful change-related signal while also prompting updates to stable endpoints, motivating closer examination of when that signal warrants revision.

We evaluate interaction as a mechanism for predicting human endpoints. Our main contributions are:
\begin{itemize}
\item A human-grounded, compute-matched evaluation design for testing the incremental predictive value of reciprocal multi-agent rollout.
\item Evidence that Synthetic improves over matched private reflection, with no detectable Final-MAE advantage over coherent non-contingent playback.
\item Evidence of predictive information in human traces beyond synthetic rollout, together with exploratory evidence of difficulty selecting when to update the predicted opinion.
\end{itemize}

\section{Related Work}
\subsection{LLMs as proxies for human responses}
Language models have been studied as proxies for human respondents and behavioral agents. Argyle et al. \cite{argyle2023out} show that demographic conditioning can induce subgroup-correlated response distributions, motivating ``silicon samples.'' Horton et al. \cite{horton2023homo} treat LLMs as simulated economic agents, while Ziems et al. \cite{ziems2024css} examine their role in computational social science. These studies motivate initial-state conditioning as a basis for human-response prediction, which we evaluate alongside explicit interaction.

\subsection{Operational prediction against human outcomes}
Recent work validates predictions against authentic human traces and choices. Conditioned Comment Prediction compares generated social-media comments with observed comments \cite{schwager2026ccp}; human-choice prediction in language-based persuasion games uses simulation to improve off-policy prediction \cite{shapira2025human}. We complement these applications by holding the human endpoint fixed and comparing the predictive mechanisms used to estimate it under matched logical compute.

\subsection{Generative social simulation}
A parallel line of work develops interactive simulations. Social Simulacra generates populated social-computing prototypes \cite{park2022social}; Generative Agents builds agents that remember, plan, and interact \cite{park2023generative}; S$^3$ simulates social-network attitudes and behavior \cite{gao2023s3}; and Concordia provides an architecture for language-mediated generative agent-based models \cite{vezhnevets2023concordia}. OASIS and AgentSociety extend this paradigm to larger populations and richer social environments \cite{yang2024oasis,piao2025agentsociety}. Our evaluation tests the incremental endpoint-predictive value of this interaction mechanism against matched independent computation.

Classical opinion-dynamics models represent social influence through compact updating rules \cite{degroot1974consensus}. LLM-generated exchanges offer a richer representation whose computational cost motivates testing what additional predictive information it preserves.

\subsection{Evaluating social-simulation fidelity}
DEBATE \cite{chuang2026debate} provides human multi-round discussions and evaluates role-playing LLMs on utterances and opinion dynamics through next-message prediction and full-dynamics simulation. Its before- and after-discussion opinions also enable an endpoint-prediction question: does generating the interaction improve prediction of the eventual human opinion? We construct independent, playback, synthetic-interaction, and human-trace conditions to answer this question, matching compute across the three multi-step conditions.

\section{Problem Formulation}
Consider a four-person discussion session $g$ and focal participant $i$. Let $X_i$ denote the focal participant's observed initial state: topic, static persona covariates, initial private slider $s_{i,0}\in\{1,\ldots,6\}$, initial private reason, and the participant's observed Round-1 public tweet. Let $Y_i=s_{i,T}$ be the participant's true final private slider after the human discussion.

A prediction condition $c$ maps an allowed information set $\mathcal{I}_{i}^{(c)}$ and a prescribed model-compute schedule to a prediction $\hat{Y}_{i}^{(c)}$. All LLM conditions use the same final prediction instruction and output space. The matched core (CMI, Placebo, Synthetic) also shares model, seed, sampling settings, logical call count, slot order, and per-slot maximum output budget.

CMI spends intermediate calls on private reflection, while Synthetic generates public and private social messages. Their controlled \emph{system comparison} estimates the total predictive value of reciprocal rollout relative to matched independent computation. Because the intermediate tasks and output forms change together, it is not a single-factor causal intervention.

Our primary loss is participant-level absolute error,
\begin{equation}
L_i^{(c)} = \left|\hat{Y}_{i}^{(c)}-Y_i\right|,
\end{equation}
and our primary estimand is
\begin{equation}
\Delta_{\mathrm{int}} = \mathrm{MAE}_{\mathrm{CMI}}-\mathrm{MAE}_{\mathrm{Syn}}.
\end{equation}
Positive $\Delta_{\mathrm{int}}$ favors Synthetic; negative values favor CMI.

We pre-specify additional contrasts. The Placebo--Synthetic contrast
\begin{equation}
\Delta_{\mathrm{cont}} = \mathrm{MAE}_{\mathrm{Placebo}}-\mathrm{MAE}_{\mathrm{Syn}}
\end{equation}
estimates the combined contribution of focal-group specificity and reciprocal contingency beyond non-contingent same-topic playback.

The real-trace contrast
\begin{equation}
\Delta_{\mathrm{human}} = \mathrm{MAE}_{\mathrm{CMI}}-\mathrm{MAE}_{\mathrm{Trace}}
\end{equation}
asks whether the predictor can use the released human trace beyond CMI. We also report $\mathrm{MAE}_{\mathrm{Syn}}-\mathrm{MAE}_{\mathrm{Trace}}$. These non-compute-matched diagnostics measure the endpoint-predictive value of trace conditioning for the tested model. All estimands concern prediction of the observed human outcome.

\section{Experimental Design}
\begin{table*}[t]
\centering
\scriptsize
\setlength{\tabcolsep}{3.2pt}
\caption{Condition contract. The matched core fixes model, sampling, 11 intermediate calls, one final call, and per-slot output ceilings. Calls are test-time calls per participant; Placebo donor generation is offline and logged separately.}
\label{tab:conditions}
\begin{tabular}{p{2.25cm}p{3.25cm}p{1.45cm}p{1.45cm}p{1.7cm}p{1.05cm}p{3.35cm}}
\toprule
Condition & Intermediate source & Reciprocal rollout? & Focal-group? & Origin & Calls & Role \\
\midrule
Initial Persistence & None & -- & -- & None & 0 & Opinion-inertia reference. \\
One-shot Independent & None & No & No & None & 1 & Initial-state endpoint prediction. \\
Compute-matched Independent & Private self-reflections & No & No & Synthetic computation & 12 & Matched independent control. \\
Placebo Interaction & Coherent same-topic donor playback & No & No & Synthetic donor & 12 & Non-contingent social playback; task form also differs from CMI. \\
Synthetic Interaction & Messages generated by current focal peers & Yes & Yes & Synthetic focal group & 12 & Primary reciprocal multi-agent rollout. \\
Human Trace & Actual focal-visible human trace & No & Yes & Human & 1 & Real-trace diagnostic; not compute-matched. \\
\bottomrule
\end{tabular}
\end{table*}

\subsection{Dataset and split}
We use the \texttt{golden} subset of DEBATE \cite{chuang2026debate}, which contains complete four-person human discussion sessions. Each participant privately reports an initial opinion on a six-point ordered slider, writes an initial public tweet, completes three rounds of communication with the other group members, and then reports a final private opinion. Each round pairs a participant with a different group member for private dialogue; the released event logs preserve public tweets, private message direction, round order, and participant identities.

Our endpoint is the participant's human \texttt{Post Opinion} field \texttt{sliderValue} on the 1--6 scale. Prediction is identity preserving: the model predicts the final slider for the same participant whose initial state it receives. The session is the experimental cluster and the participant is the prediction unit.

To construct Placebo donors independently of evaluation sessions, we remove 15 singleton-topic sessions for which no same-topic reference session exists. This leaves 249 complete sessions across 92 topics. We use a topic-constrained group-level split with seed 42: 199 sessions (796 participants, 92 topics) form a reference pool and 50 sessions (200 participants, 40 topics) form the evaluation set. Every evaluation topic retains at least one same-topic reference session. The reference pool supplies fixed same-topic donor trajectories for Placebo, with no training of the prediction model.

\subsection{Common initial state and information contract}
All LLM conditions receive the same focal initial state: topic, static demographic/persona fields, the participant's human initial slider, human initial reason, and human Round-1 public tweet. Static profile fields are recorded in the dataset's exit-survey record but treated only as time-invariant persona covariates; post-discussion opinions and reasons are excluded from all runner inputs. The human Round-1 tweet is treated as an observed initial public state and is never regenerated.

The protocol enforces a strict information contract. An individual Synthetic agent may observe public tweets visible so far and its own sent/received private messages, but it may not directly inspect peers' private profiles, initial sliders, or initial reasons. CMI may observe only the focal initial state and its own previous private reflections. Placebo may observe a pre-generated same-topic donor trajectory but never messages produced by its current focal peers. Human Trace contains only the focal participant's actual pre-final public and private interaction history; private messages between other dyads, final opinion fields, and final reasons are excluded.

\subsection{Six prediction conditions}
\paragraph{Initial Persistence.} A deterministic no-LLM baseline predicts $\hat{Y}_i=s_{i,0}$. This measures the contribution of opinion inertia.

\paragraph{One-shot Independent.} The model receives only the focal initial state and directly predicts the final slider in one call. This is the basic non-interactive endpoint predictor.

\paragraph{Compute-matched Independent (CMI)} To control for iterative computation, CMI executes one private reflection for every intermediate generation slot used by Synthetic, followed by the same final prediction call. It receives no peer information. Reflections accumulate only in the focal participant's private context and are never shared.

\paragraph{Placebo Interaction.} To test socially structured exposure without focal-group feedback, each evaluation session is assigned one fixed same-topic donor session from the reference pool. We generate a complete Synthetic trajectory for that donor and replay it to the evaluation participants in the same interaction-shaped schedule. Participant identities are aligned by a stable within-session index ($p_0\!\rightarrow\!p'_0,\ldots,p_3\!\rightarrow\!p'_3$) for all rounds. The focal participant's generated replies do not alter the future donor stream. Placebo preserves topicality, discourse form, sequential exposure, and model-compute schedule while removing focal-group specificity and reciprocal contingency.

\paragraph{Synthetic Interaction.} Four focal digital twins interact using the session's actual human round-by-round pairing structure recovered from sender/recipient logs. Public messages are visible group-wide; private messages are visible only within the active dyad. A generated action can change a peer's later context, so the condition instantiates genuine reciprocal interaction.

\paragraph{Human Trace.} To assess predictive information in observed interaction, the model receives the focal participant's actual chronological pre-final human trace together with the common initial state and predicts the final slider in one call. This separate, non-compute-matched diagnostic tests the information the predictor can use from the released focal-visible trace.

\subsection{Matched generation schedule}
CMI, Placebo, and Synthetic share the same logical model budget. Round-1 public tweets are observed human inputs and incur no model call. Each participant then executes 11 intermediate slots: three private-message-class slots in Round 1, one public-tweet slot plus three private-message slots in Round 2, and the same four slots in Round 3. A final prediction call yields 12 calls per participant (48 per four-person session). Within each dyad we pre-specify six alternating turns, with a stable lower-index participant speaking first. In Synthetic, Round-2 and Round-3 public tweets are generated behind a barrier so no participant sees another same-round generated tweet until all four are complete.

Under protocol version 0.3.0, every intermediate call has a maximum output budget of 256 tokens and the final prediction call has 64. Matching is defined by model, experiment seed, sampling settings, logical call count, slot order, and per-slot maximum output budget; realized token counts need not be identical. Donor-generation cost is logged separately from Placebo target-side compute.

\subsection{Model and prompting}
All LLM conditions use \texttt{gpt-4o-mini-2024-07-18} to align the model choice with DEBATE's original experiments and facilitate comparison with that setup \cite{chuang2026debate}. We use temperature 0.7, top-$p$ 1.0, and experiment seeds $\{0,1,2\}$. Each call contains one common system message specifying faithful role simulation and one user message containing the allowed persona/context, the current task, and a strict JSON output contract. Simulated dialogue history is serialized as observed context inside the user message, with no mapping onto API-level user/assistant roles. All LLM conditions share the same final prediction instruction and return exactly one integer slider value in JSON. Invalid outputs are retried under unchanged sampling settings; values are never clipped or imputed.

\subsection{Evaluation}
Our primary metric is participant-level final-opinion MAE:
\begin{equation}
\mathrm{MAE}=\frac{1}{N}\sum_i |\hat{s}_{i,T}-s_{i,T}|.
\end{equation}
We additionally report \textbf{Direction Error}, comparing the sign of human and predicted opinion change relative to the shared human initial slider; \textbf{Final Distribution EMD} (earth mover's distance), a one-dimensional Wasserstein distance between human and predicted final slider distributions computed separately within each topic and then macro-averaged across topics; and \textbf{Convergence-change MAE}, which compares the change in within-session slider standard deviation (population SD, $\mathrm{ddof}=0$) between human and predicted groups.

Metrics are computed separately for each stochastic seed before seed-level aggregation. Uncertainty for condition contrasts uses 2,000 paired cluster-bootstrap resamples at the session level, keeping all four participants in a session together, with a fixed bootstrap seed of 42 and 95\% confidence intervals (CIs). The primary contrast is CMI $-$ Synthetic; secondary contrasts are Placebo $-$ Synthetic, CMI $-$ Human Trace, and Synthetic $-$ Human Trace.

\section{Results}
\begin{table*}[t]
\centering
\small
\caption{Full-run metrics. Lower is better for all metrics. Stochastic results are means of seed-level estimates; Persistence is deterministic. CMI, Placebo, and Synthetic form the compute-matched core.}
\label{tab:mainresults}
\begin{tabular}{lcccc}
\toprule
Condition & Final MAE $\downarrow$ & Direction Error $\downarrow$ & Topic-macro EMD $\downarrow$ & Convergence MAE $\downarrow$ \\
\midrule
Initial Persistence & 0.745 & 0.445 & 0.599 & 0.432 \\
One-shot Independent & 0.843 & 0.502 & 0.657 & 0.390 \\
Compute-matched Independent & 1.450 & 0.723 & 1.209 & 0.669 \\
Placebo Interaction & 1.145 & 0.643 & 0.981 & 0.554 \\
Synthetic Interaction & 1.135 & 0.632 & 0.954 & 0.666 \\
Human Trace & 0.940 & 0.538 & 0.837 & 0.547 \\
\bottomrule
\end{tabular}
\end{table*}

\subsection{Predictive validity without interaction}
Initial Persistence and One-shot Independent provide strong initial-state predictions, with aggregate Final MAE of 0.745 and 0.843, respectively (Table~\ref{tab:mainresults}). Both are lower than Synthetic (\SyntheticMAE{}). In \emph{exploratory} paired session-level bootstrap comparisons, Synthetic $-$ Persistence is $+0.390$ (95\% CI [0.228, 0.545]) and Synthetic $-$ One-shot is $+0.292$ (95\% CI [0.188, 0.403]). These contextual comparisons use the same bootstrap procedure as the four pre-specified contrasts.

The human endpoint is highly persistent: 55.5\% of participants report an unchanged final slider, 26.0\% move exactly one point, and 18.5\% move at least two. Mean absolute movement is 0.745 and the median is zero. An \emph{exploratory}, outcome-defined subgroup diagnostic shows how the unchanged majority drives Persistence's aggregate advantage: it has zero MAE for the 111 unchanged participants but 1.674 for the 89 who changed. Among changed participants, Synthetic has descriptively lower MAE than Persistence (1.341 versus 1.674), although One-shot remains lower at 1.277 and Human Trace is lowest at 1.146 (Appendix~\ref{app:subgroups}).

\subsection{Explicit rollout versus compute-matched independent inference}
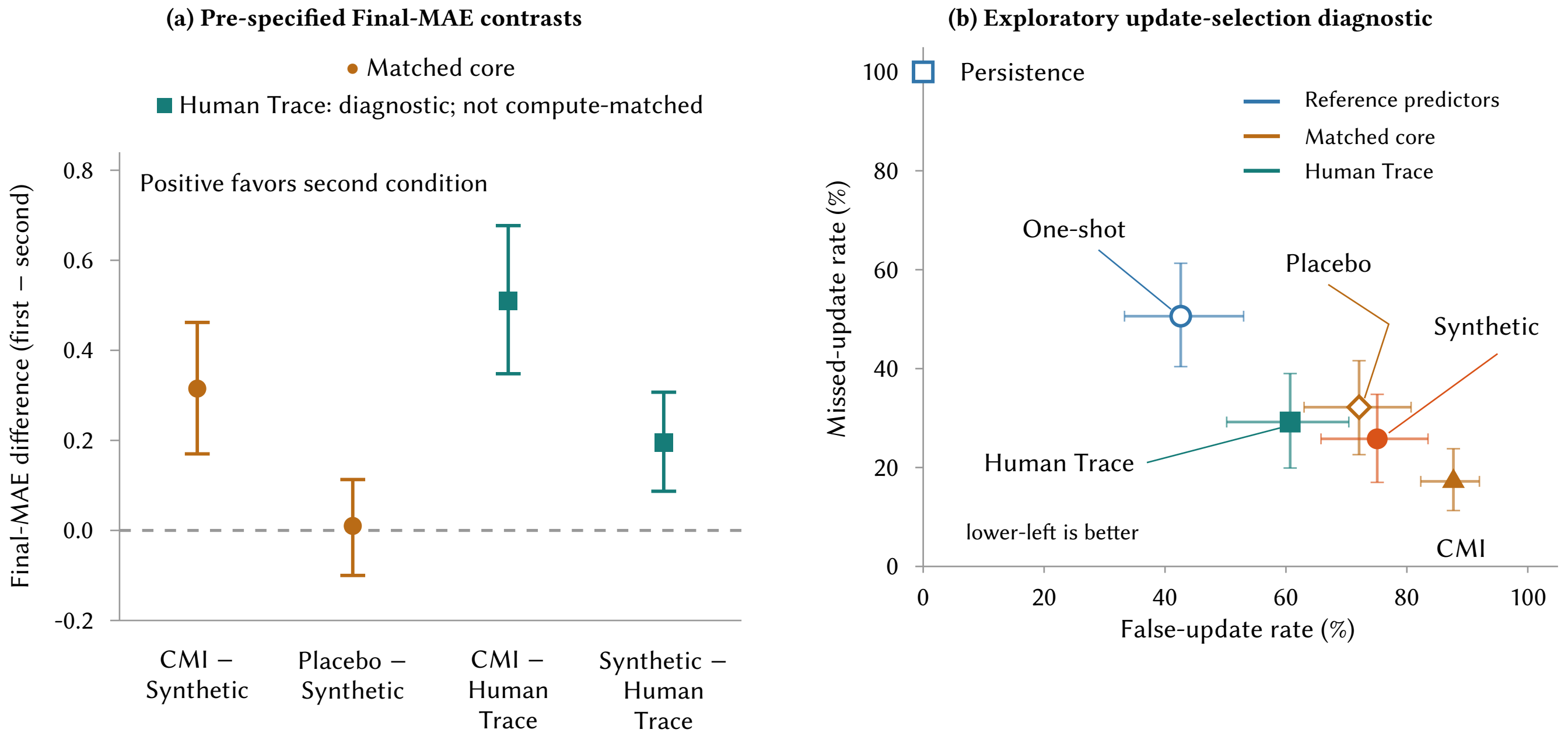
\begin{figure*}[t]
\centering
\begin{minipage}[t]{0.48\textwidth}
\centering
{\small\textbf{(a) Pre-specified Final-MAE contrasts}}\par\medskip
\resizebox{\linewidth}{!}{\begin{tikzpicture}[x=1.45cm,y=4.2cm,font=\sffamily\footnotesize]
\definecolor{effectcore}{HTML}{B96B16}
\definecolor{effecttrace}{HTML}{167C78}
\draw[gray!80] (-0.5,-0.2) -- (-0.5,0.84);
\draw[gray!80] (-0.5,-0.2) -- (3.5,-0.2);
\draw[dashed,thick,gray!80] (-0.5,0) -- (3.5,0);
\foreach \tick in {-0.2,0.0,0.2,0.4,0.6,0.8} {
  \draw[gray!80] (-0.56,\tick) -- (-0.5,\tick);
  \node[anchor=east] at (-0.59,\tick) {\tick};
}
\node[rotate=90] at (-1.13,0.32) {Final-MAE difference (first $-$ second)};
\node[anchor=north west] at (-0.45,0.82) {Positive favors second condition};
\node[align=center] at (1.5,1.03) {\textcolor{effectcore}{$\bullet$}\ Matched core};
\node[align=center] at (1.5,0.94) {\textcolor{effecttrace}{\rule{4pt}{4pt}}\ Human Trace: diagnostic; not compute-matched};
\foreach \position/\estimate/\lower/\upper in {
  0/\PrimaryDelta/\PrimaryCILow/\PrimaryCIHigh,
  1/\PlaceboDelta/\PlaceboCILow/\PlaceboCIHigh} {
  \draw[effectcore,line width=0.9pt] (\position,\lower) -- (\position,\upper);
  \draw[effectcore,line width=0.9pt] (\position-0.08,\lower) -- (\position+0.08,\lower);
  \draw[effectcore,line width=0.9pt] (\position-0.08,\upper) -- (\position+0.08,\upper);
  \fill[effectcore] (\position,\estimate) circle[radius=2.4pt];
}
\foreach \position/\estimate/\lower/\upper in {
  2/\OracleDelta/\OracleCILow/\OracleCIHigh,
  3/\SyntheticOracleDelta/\SyntheticOracleCILow/\SyntheticOracleCIHigh} {
  \draw[effecttrace,line width=0.9pt] (\position,\lower) -- (\position,\upper);
  \draw[effecttrace,line width=0.9pt] (\position-0.08,\lower) -- (\position+0.08,\lower);
  \draw[effecttrace,line width=0.9pt] (\position-0.08,\upper) -- (\position+0.08,\upper);
  \node[fill=effecttrace,inner sep=0pt,minimum size=4.8pt] at (\position,\estimate) {};
}
\node[anchor=north,align=center] at (0,-0.24) {CMI $-$\\Synthetic};
\node[anchor=north,align=center] at (1,-0.24) {Placebo $-$\\Synthetic};
\node[anchor=north,align=center] at (2,-0.24) {CMI $-$\\Human\\Trace};
\node[anchor=north,align=center] at (3,-0.24) {Synthetic $-$\\Human\\Trace};
\end{tikzpicture}}
\end{minipage}\hfill
\begin{minipage}[t]{0.48\textwidth}
\centering
{\small\textbf{(b) Exploratory update-selection diagnostic}}\par\medskip
\resizebox{\linewidth}{!}{\begin{tikzpicture}[x=0.055cm,y=0.045cm,font=\sffamily\footnotesize,
  referencepoint/.style={circle,draw=updatereference,fill=white,inner sep=0pt,minimum size=5pt,line width=0.9pt},
  cmipoint/.style={regular polygon,regular polygon sides=3,draw=updatecore,fill=updatecore,inner sep=0pt,minimum size=6pt},
  placebopoint/.style={diamond,draw=updatecore,fill=white,inner sep=0pt,minimum size=6pt,line width=0.9pt},
  syntheticpoint/.style={circle,draw=updatesynthetic,fill=updatesynthetic,inner sep=0pt,minimum size=5pt},
  tracepoint/.style={rectangle,draw=updatetrace,fill=updatetrace,inner sep=0pt,minimum size=5pt}]
\definecolor{updatereference}{HTML}{3276AB}
\definecolor{updatecore}{HTML}{B96B16}
\definecolor{updatesynthetic}{HTML}{D95319}
\definecolor{updatetrace}{HTML}{167C78}
\draw[gray!80] (0,0) -- (105,0);
\draw[gray!80] (0,0) -- (0,105);
\foreach \tick in {0,20,40,60,80,100} {
  \draw[gray!80] (\tick,0) -- (\tick,-1.3);
  \node[anchor=north] at (\tick,-2) {\tick};
  \draw[gray!80] (0,\tick) -- (-1.3,\tick);
  \node[anchor=east] at (-2,\tick) {\tick};
}
\node at (52,-13) {False-update rate (\%)};
\node[rotate=90] at (-14,52) {Missed-update rate (\%)};
\node[anchor=west,font=\sffamily\scriptsize] at (5,7) {lower-left is better};
\foreach \falseupdate/\fulow/\fuhigh/\missed/\mulow/\muhigh/\tone/\marker in {
  42.6/33.3/53.0/50.6/40.4/61.3/updatereference/referencepoint,
  87.7/82.3/92.0/17.2/11.3/23.8/updatecore/cmipoint,
  72.1/63.0/80.7/32.2/22.6/41.6/updatecore/placebopoint,
  75.1/65.8/83.5/25.8/17.0/34.8/updatesynthetic/syntheticpoint,
  60.7/50.2/70.4/29.2/19.9/39.0/updatetrace/tracepoint} {
  \draw[\tone,opacity=0.65,line width=0.7pt] (\fulow,\missed) -- (\fuhigh,\missed);
  \draw[\tone,opacity=0.65,line width=0.7pt] (\falseupdate,\mulow) -- (\falseupdate,\muhigh);
  \draw[\tone,opacity=0.65] (\fulow,\missed-1.1) -- (\fulow,\missed+1.1);
  \draw[\tone,opacity=0.65] (\fuhigh,\missed-1.1) -- (\fuhigh,\missed+1.1);
  \draw[\tone,opacity=0.65] (\falseupdate-1.1,\mulow) -- (\falseupdate+1.1,\mulow);
  \draw[\tone,opacity=0.65] (\falseupdate-1.1,\muhigh) -- (\falseupdate+1.1,\muhigh);
}
\foreach \falseupdate/\missed/\marker in {
  42.6/50.6/referencepoint,87.7/17.2/cmipoint,72.1/32.2/placebopoint,
  75.1/25.8/syntheticpoint,60.7/29.2/tracepoint} {
  \node[\marker] at (\falseupdate,\missed) {};
}
\node[rectangle,draw=updatereference,fill=white,inner sep=0pt,minimum size=5pt,line width=0.9pt] at (0,100) {};
\node[anchor=west] at (4,100) {Persistence};
\draw[updatereference,thin] (41,52) -- (29,64);
\node[anchor=south] at (25,64) {One-shot};
\draw[updatecore,thin] (73,34) -- (77,49) -- (67,57);
\node[anchor=south] at (67,57) {Placebo};
\draw[updatesynthetic,thin] (77,27) -- (95,43);
\node[anchor=south east] at (104,43) {Synthetic};
\draw[updatetrace,thin] (59,28) -- (37,21);
\node[anchor=east,align=center] at (37,21) {Human Trace};
\node[anchor=north] at (89,8) {CMI};
\draw[updatereference,line width=1pt] (53,94) -- (59,94);
\node[anchor=west,font=\sffamily\scriptsize] at (61,94) {Reference predictors};
\draw[updatecore,line width=1pt] (53,87) -- (59,87);
\node[anchor=west,font=\sffamily\scriptsize] at (61,87) {Matched core};
\draw[updatetrace,line width=1pt] (53,80) -- (59,80);
\node[anchor=west,font=\sffamily\scriptsize] at (61,80) {Human Trace};
\end{tikzpicture}}
\end{minipage}
\caption{(a) The four pre-specified Final-MAE contrasts with 95\% paired session-level bootstrap CIs. Positive values favor the second condition; Human Trace comparisons are diagnostic and not compute-matched. The unresolved Placebo--Synthetic contrast does not establish equivalence. (b) Post-hoc false-update and missed-update rates with marginal 95\% bootstrap intervals for stochastic conditions; Persistence is deterministic. Direct labels and distinct markers identify conditions. Lower-left is better. Human Trace trades fewer missed updates for more false updates relative to One-shot, without a resolved gain in balanced update accuracy.}
\Description{Panel a retains four pre-specified MAE differences and intervals: CMI minus Synthetic 0.315 [0.170, 0.462]; Placebo minus Synthetic 0.010 [-0.100, 0.113]; CMI minus Human Trace 0.510 [0.348, 0.677]; Synthetic minus Human Trace 0.195 [0.087, 0.307]. Panel b is an exploratory scatter plot of false-update versus missed-update percentages: Persistence (0.0, 100.0), One-shot (42.6, 50.6), CMI (87.7, 17.2), Placebo (72.1, 32.2), Synthetic (75.1, 25.8), Human Trace (60.7, 29.2). Horizontal and vertical bars are marginal bootstrap intervals, not joint confidence regions.}
\label{fig:effects}
\end{figure*}

Synthetic Interaction has lower Final MAE than CMI (\SyntheticMAE{} versus \CMIMAE{}). The primary contrast is $\Delta_{\mathrm{int}}=+\PrimaryDelta$ (95\% CI [$\PrimaryCILow$, $\PrimaryCIHigh$]), resolving the comparison in favor of Synthetic. Under the same model and logical compute schedule, the complete reciprocal rollout predicts final opinions more accurately than repeated private reflection. Figure~\ref{fig:effects}a reports the four pre-specified contrasts; positive values favor the second condition.

\subsection{Reciprocal interaction versus non-contingent social playback}
Placebo and Synthetic have Final MAE of \PlaceboMAE{} and \SyntheticMAE{}, respectively. The Placebo--Synthetic difference is $+\PlaceboDelta$ (95\% CI [$\PlaceboCILow$, $\PlaceboCIHigh$]). We detect no Final-MAE advantage of focal-group reciprocal rollout over coherent same-topic non-contingent donor playback. The interval permits advantages in either direction and is not evidence of equivalence. Focal-group specificity and reciprocal contingency change jointly, so this comparison assesses their combined contribution, not reciprocity in isolation.

The secondary metrics show distinct tradeoffs: Synthetic's Direction Error and topic-macro EMD are descriptively lower than Placebo's (0.632 versus 0.643 and 0.954 versus 0.981), while its Convergence MAE is higher (0.666 versus 0.554). Their relative performance thus depends on the evaluation target.

\subsection{Observed human interaction versus synthetic rollout}
Human Trace has Final MAE \OracleMAE{}. Its advantages over CMI and Synthetic are both resolved: CMI $-$ Human Trace is $+\OracleDelta$ (95\% CI [$\OracleCILow$, $\OracleCIHigh$]), and Synthetic $-$ Human Trace is $+\SyntheticOracleDelta$ (95\% CI [$\SyntheticOracleCILow$, $\SyntheticOracleCIHigh$]). These non-compute-matched diagnostics show that the predictor uses the released human interaction trace more effectively than either repeated private reflection or Synthetic rollout. The observed trace supplies usable predictive signal that the synthetic trajectory does not fully recover.

\subsection{Excess predicted movement under repeated reflection}
As a diagnostic of CMI's error, we examine predicted movement from the initial opinion. CMI predicts mean absolute movement of 1.265, compared with 0.745 for the human endpoint, and leaves only 14.5\% unchanged, compared with 55.5\% of humans (Table~\ref{tab:movement}). It predicts moves of at least two points for 32.8\%, compared with 18.5\% of humans. Placebo, Synthetic, and Human Trace also predict fewer unchanged endpoints than humans, but their movement is less extreme than CMI's. One-shot predicts mean absolute movement of 0.578 and 54.3\% unchanged.

Implementation checks found no runner or context bug in CMI. Qualitative inspection of sampled trajectories identified progressive self-persuasion and drift as the dominant pattern, alongside repeated reconsideration and some polarization. These observations support a behavioral, model-induced drift interpretation while leaving its causal mechanism open. Repeated private reflection over-predicts movement in this short-horizon, persistent opinion task.

\subsection{Update selection under observed-trace conditioning}
\label{sec:update-selection}
We examine update selection post-hoc to understand when richer interaction information improves endpoint prediction (Figure~\ref{fig:effects}b). A false update changes the prediction for an unchanged human endpoint; a missed update preserves the initial slider for a changed endpoint. The corresponding rates measure unnecessary revision among stable endpoints and overlooked revision among changed endpoints. Balanced update accuracy summarizes performance across both groups (Appendix~\ref{app:subgroups}).

The Human Trace--One-shot aggregate Final-MAE contrast is unresolved: $+0.097$ (95\% CI [$-0.030$, 0.232]), with MAEs of 0.940 and 0.843, respectively. Relative to One-shot, Human Trace has an 18.0-percentage-point higher false-update rate (95\% CI [7.2, 28.5]) and a 21.3-point lower missed-update rate (difference $-21.3$, 95\% CI [$-33.3$, $-8.9$]). The balanced update accuracy difference is $+1.7$ points (95\% CI [$-6.2$, 10.3]), an unresolved estimate.

Among observed changers, Human Trace--One-shot MAE is $-0.131$ (95\% CI [$-0.343$, 0.067]), also unresolved. Among unchanged endpoints it is $+0.279$ (95\% CI [0.145, 0.417]). Among observed changers, the correct-direction rate is 14.2 points higher for Human Trace (95\% CI [3.4, 25.4]). Observed-trace conditioning is thus associated with more frequent movement in the correct direction among observed changers, alongside substantially more false updates on stable endpoints. These post-hoc, outcome-defined comparisons support an exploratory interpretation of update selection; they are not confirmatory subgroup findings.

\subsection{Interpreting the Controlled Comparisons}
Reference comparisons distinguish opinion inertia (Persistence), direct initial-state prediction (One-shot), and iterative private computation (CMI). CMI--Synthetic tests the total predictive value of replacing private reflection with reciprocal rollout under matched logical compute. CMI--Placebo instead replaces private reflection with coherent social playback, jointly changing information source, task, and output form. Placebo--Synthetic then tests the combined contribution of focal-group specificity and reciprocity. Human Trace comparisons quantify the endpoint-error gap between observed-trace conditioning and each generated intermediate computation. Together, these comparisons separate the roles of independent inference, social exposure, focal-group rollout, and usable human-trace information.

\section{Discussion}
\subsection{Explicit interaction versus matched independent computation}
Synthetic uses the matched logical budget more effectively than CMI. It replaces repeated private reflection with social-message generation and exposure while holding the model, call schedule, and per-slot output ceilings fixed. The movement diagnostic suggests why private reflection performs poorly here: it repeatedly revises opinions whose human endpoints are often stable. The finding concerns how intermediate computation is organized and what predictive information it preserves.

\subsection{Reciprocal focal-group interaction versus playback}
Coherent non-contingent playback provides an important comparison for Synthetic's advantage over CMI. The unresolved Placebo--Synthetic contrast leaves room for gains or losses from the joint package of focal-group specificity and reciprocity. The observed results therefore support socially structured computation as a useful alternative to private reflection, while leaving the additional value of focal-group reciprocal rollout unresolved. This distinction motivates evaluating social exposure and reciprocal reenactment separately when designing endpoint predictors.

\subsection{Observed human traces versus synthetic rollout}
Human Trace predicts final opinions more accurately than Synthetic. The released discussion thus contains information the predictor can use that generated interaction does not fully recover. This diagnostic gap motivates better representations of consequential social evidence, including compressed histories and selective retention of informative exchanges. Human Trace's aggregate Final-MAE contrast with One-shot remains unresolved, raising the further question of how the predictor applies this additional information.

\subsection{Update selection as a predictive challenge}
The exploratory diagnostics identify a sensitivity--specificity tradeoff. Compared with One-shot, Human Trace misses fewer observed changes and predicts their direction correctly more often, but also updates more stable endpoints unnecessarily. Balanced update accuracy remains unresolved. This points to update selection as the key challenge: interaction is predictively useful only when the model can distinguish evidence that warrants revision from evidence that should leave its prediction unchanged.

These post-hoc results motivate future predictive social simulators that selectively instantiate, retain, or act on interaction according to its likely relevance to the predicted outcome. Compressed histories, representations of evolving opinions, and records of consequential events are candidate approaches. This direction is relevant to social-media and broader societal simulators such as OASIS and AgentSociety \cite{yang2024oasis,piao2025agentsociety}. If interaction carries no incremental predictive value for a target, omitting it is a valid predictive solution.

\subsection{Limitations}
The study uses one benchmark of four-person, three-round discussions about relatively durable political and social opinions. Strong endpoint persistence limits extrapolation to long-horizon coordination, network diffusion, or tasks whose intermediate actions are themselves targets. We use one LLM family and a fixed schedule; the CMI failure mode need not generalize to other models or tasks. The matched core supports controlled system comparisons, with information source and task form varying across conditions. Placebo donors are synthetic same-topic reference trajectories. Static persona fields come from exit-survey records, motivating future profile-disabled checks. Human Trace observes only released focal-visible information and is not a theoretical information ceiling; its performance reflects the tested model, prompt, and schedule. Update-selection diagnostics are post-hoc, and changed/unchanged analyses condition on the realized human outcome. They motivate a mechanism hypothesis, with prospective update policies left for future evaluation.

\section{Conclusion}
Our controlled evaluation shows that Synthetic Interaction improves endpoint prediction over private deliberation under the same logical compute budget. Its Final-MAE advantage over coherent non-contingent playback remains unresolved, with focal-group specificity and reciprocal contingency varying jointly. The observed human trace is more predictive than Synthetic, while Persistence and One-shot remain strong aggregate endpoint predictors in this persistent opinion task.

Exploratory diagnostics associate trace conditioning with greater responsiveness to observed changes and more unnecessary updates of stable endpoints. They motivate update selection as a research direction: deciding when interaction warrants revision and when the initial prediction should be preserved. Future predictive social simulators should use interaction selectively, including omitting it when it adds no predictive value for the target.

\bibliographystyle{ACM-Reference-Format}
\bibliography{references}
\appendix
\section{Reproducibility Details}
\label{app:repro}
The frozen protocol used for the main runs is version 0.3.0. The evaluation set contains 50 four-person sessions (200 participants); stochastic conditions use seeds 0, 1, and 2. CMI, Placebo, and Synthetic use 12 logical calls per participant, with 11 intermediate calls capped at 256 output tokens and one final call capped at 64. One-shot and Human Trace use one final prediction call; Initial Persistence uses no LLM call. Actual input/output token counts are logged but are not forced to match.

Reported metrics were independently recomputed from the formal prediction outputs and matched the evaluation outputs. Metrics are computed separately for each stochastic seed before seed-level aggregation. Final Opinion MAE is the primary metric; Direction Error, topic-macro Final Distribution EMD, and Convergence-change MAE are also reported. Contrasts use 2,000 paired session-level bootstrap resamples, retaining the four participants in each session together, with bootstrap seed 42 and 95\% confidence intervals. Positive Final-MAE contrasts favor the second condition. Compute matching fixes model, experiment seed, sampling settings, logical call count, slot order, and per-slot maximum output budget rather than realized token counts. Donor-generation cost is recorded separately from Placebo target-side compute. Human Trace is a separate, non-compute-matched diagnostic.

\section{Metric Definitions}
Direction Error is
\begin{equation}
\frac{1}{N}\sum_i \mathbf{1}\left[\mathrm{sign}(\hat{s}_{i,T}-s_{i,0}) \neq \mathrm{sign}(s_{i,T}-s_{i,0})\right].
\end{equation}
For Final Distribution EMD, we compute the empirical distribution over slider values $\{1,\ldots,6\}$ within each topic and use one-dimensional Wasserstein-1 distance with unit spacing, then macro-average topics. For Convergence-change MAE, each complete four-person session uses population standard deviation,
\begin{equation}
\Delta SD_g = SD_g(s_T)-SD_g(s_0),
\end{equation}
and we average $|\Delta \widehat{SD}_g-\Delta SD_g|$ across sessions.

\section{Condition Information Summary}
\begin{table}[h]
\centering
\small
\begin{tabular}{lccc}
\toprule
Condition & Focal initial & Synthetic social & Human trace \\
\midrule
Persistence & slider only & No & No \\
One-shot & Yes & No & No \\
CMI & Yes & No & No \\
Placebo & Yes & donor playback & No \\
Synthetic & Yes & current group & No \\
Human Trace & Yes & No & focal-visible \\
\bottomrule
\end{tabular}
\end{table}

\section{Exploratory Endpoint Diagnostics}
\label{app:subgroups}
\begin{table}[t]
\centering
\small
\setlength{\tabcolsep}{3.5pt}
\caption{Exploratory movement from the human initial slider. Mean absolute movement is in slider points; percentages summarize predicted endpoints across seeds for LLM conditions. Human actual is observed once.}
\label{tab:movement}
\begin{tabular}{lrrr}
\toprule
Condition & Mean abs. & Unchanged & Move $\geq 2$ \\
\midrule
Human actual & 0.745 & 55.5\% & 18.5\% \\
One-shot & 0.578 & 54.3\% & 10.0\% \\
CMI & 1.265 & 14.5\% & 32.8\% \\
Placebo & 0.883 & 29.8\% & 16.0\% \\
Synthetic & 0.973 & 25.3\% & 19.3\% \\
Human Trace & 0.892 & 34.8\% & 18.8\% \\
\bottomrule
\end{tabular}
\end{table}
Human absolute movement has mean 0.745 and median zero. Of the 200 participants, 55.5\% remain unchanged, 26.0\% move exactly one point, and 18.5\% move at least two points. Signed movement is negative for 21.5\%, zero for 55.5\%, and positive for 23.0\%.

Table~\ref{tab:subgroups} separates Final MAE by whether the observed human endpoint changed. These outcome-defined subgroups are exploratory; the entries are descriptive, with no confirmatory subgroup inference. Persistence's zero error on the unchanged majority drives its aggregate advantage. Among changed participants, Synthetic improves over Persistence, but One-shot is descriptively more accurate than Synthetic and Human Trace has the lowest error.
\begin{table}[h]
\centering
\small
\caption{Exploratory Final MAE by observed human change. Stochastic entries average seed-level subgroup MAEs. These are descriptive, outcome-defined comparisons.}
\label{tab:subgroups}
\begin{tabular}{lrr}
\toprule
Condition & Unchanged ($N=111$) & Changed ($N=89$) \\
\midrule
Persistence & 0.000 & 1.674 \\
One-shot & 0.495 & 1.277 \\
CMI & 1.351 & 1.573 \\
Placebo & 0.907 & 1.442 \\
Synthetic & 0.970 & 1.341 \\
Human Trace & 0.775 & 1.146 \\
\bottomrule
\end{tabular}
\end{table}

For the post-hoc update-selection analysis, an update means a predicted endpoint different from the human initial slider. False-update rate (FUR) is the fraction of observed unchanged endpoints predicted to update; missed-update rate (MUR) is the fraction of observed changed endpoints predicted not to update. Balanced update accuracy is $1-(\mathrm{FUR}+\mathrm{MUR})/2$, with rates expressed as proportions. Correct-direction rate among observed changers requires the predicted change to have the same sign as the human change. Marginal rate intervals in Figure~\ref{fig:effects}b are not joint confidence regions. Paired contrasts need not equal differences between rounded marginal rates.

\end{document}